\documentclass[sigconf]{acmart}
\AtBeginDocument{%
  }

\usepackage{booktabs}
\usepackage{multirow}

\setcopyright{acmlicensed}
\copyrightyear{2026}
\acmYear{2026}
\acmDOI{10.1145/3776574.3831226}
\acmConference[ICMI 2026]{ACM International Conference on Multimodal Interaction}{Oct 05--09,
  2026}{Napoli, Italy}
\acmISBN{978-1-4503-XXXX-X/2018/06}
\renewcommand\footnotetextcopyrightpermission[1]{}

\begin{document}

\title{Human-as-a-Sensor: Inferring Individual States from Teammates Alone via Latent Group State Modeling}

\author{Zhaobo Zheng}
\orcid{0000-0002-1277-2476}
\affiliation{%
  \institution{Honda Research Institute}
  \city{San Jose}
  \state{CA}
  \country{USA}
}

\author{Navid Salami Pargoo}
\affiliation{%
  \institution{Rutgers University}
  \city{New Brunswick}
  \state{NJ}
  \country{USA}}

\author{Kumar Akash}
\affiliation{%
  \institution{Honda Research Institute}
  \city{San Jose}
  \state{CA}
  \country{USA}
}

\author{Teruhisa Misu}
\affiliation{%
 \institution{Honda Research Institute}
 \city{San Jose}
 \state{CA}
 \country{USA}}

\renewcommand{\shortauthors}{Zheng et al.}

\begin{abstract}
Can an individual's internal state be inferred in the absence of direct observation? This question is increasingly critical in multimodal interaction settings where privacy constraints, occlusion, or sensor failure render self-centric sensing unreliable or unavailable. In this paper, we introduce a novel task formulation for multimodal interaction analysis, termed \textit{human-as-a-sensor}, in which the state of a target individual is inferred exclusively from the multimodal behavior of their teammates. We investigate this problem in the context of group collaboration, focusing on the estimation of individual engagement and emergent leadership. To address the inherent challenges of this setting, we propose a Latent Group State Model (LGSM), a structured framework that first encodes teammates' multimodal signals into a shared latent representation capturing group interaction dynamics, and subsequently performs target-conditioned inference. We evaluate the proposed formulation and model on a multimodal dataset of three-person teams. Our results demonstrate that LGSM significantly outperforms conventional machine learning, deep learning, and vision-language model baselines in the others-only setting. Analyses indicate that performance gains are most pronounced in interaction-dense segments, that multimodal fusion plays a critical role in improvements. Rather than substituting direct sensing, the proposed formulation offers a complementary paradigm for privacy-aware and robust multimodal interaction analysis in scenarios where direct observation is infeasible or intentionally restricted. 
\end{abstract}


\begin{teaserfigure}
  \includegraphics[width=\textwidth]{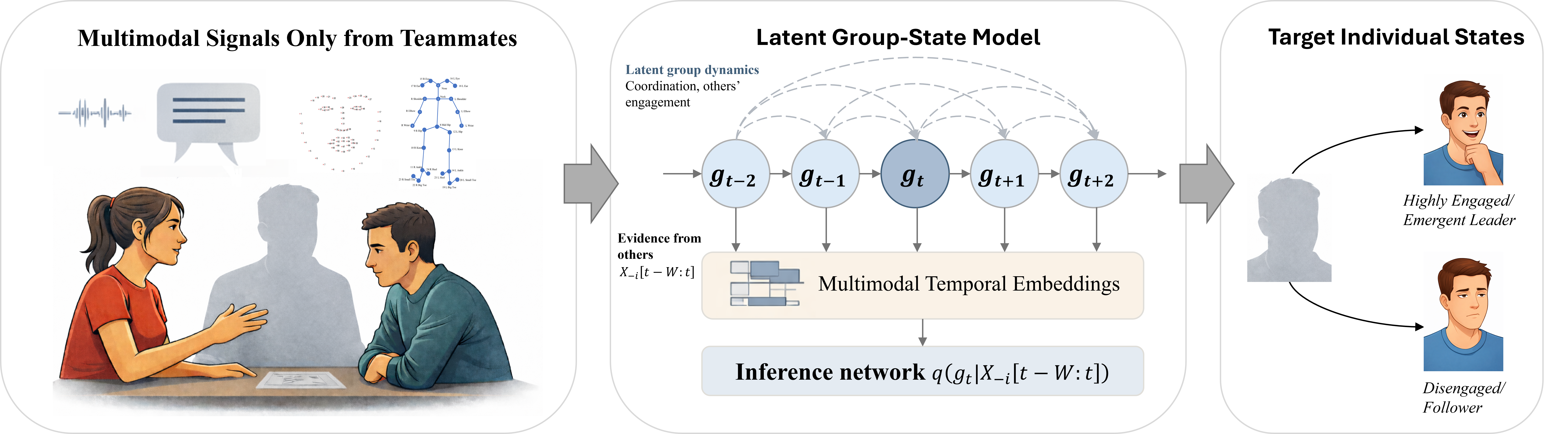}
  \caption{Human-as-a-sensor Pipeline: Estimating individual states using only teammate's multimodal signals through latent modeling of group interaction dynamics}
  \label{fig:teaser}
\end{teaserfigure}


\maketitle

\section{Introduction}

Understanding an individual's internal state is fundamental to effective group collaborations and human-AI teaming \cite{wilson2018collaborative}. Internal states such as engagement \cite{singh2023attention}\cite{dermouche2019engagement}, confidence, and emergent leadership \cite{muller2019leadership} directly influence coordination, trust, and collective performance \cite{lee2004trust}\cite{barsade2002ripple}. Accurate estimation of these internal states enables a wide range of applications, such as socially aware embodied AI agents, intelligent interfaces, and real-time assessment of group dynamics \cite{baltruvsaitis2018multimodal}. Internal states are not directly observable but are expressed through a combination of behavioral signals such as facial expressions, vocal activity, eye gaze, and body movements \cite{zhang2024deep}. Moreover, they are inherently dynamic and evolves overtime, especially in group and human-AI interactions where members influence each other frequently\cite{herbuela2025multimodal}.

Most prior work on multimodal human state sensing follows a self-centric sensing paradigm. In this method, individual's internal state is inferred from their own observable signals \cite{funk24_noxij}, and sometimes the surrounding environment \cite{mueller24_multimediate, funk24_noxij}. While effective, this paradigm assumes direct access to the target individual's multimodal data, which is an inherently intensifying challenge in real-world scenarios. Sensors are prone to failure, visual and auditory signals can be occluded or degraded by noise, and privacy constraints may limit the use of personal sensing modalities \cite{ma23_noisy,lin23_missmodal,yang24_privacysensing}. Together, these challenges motivate the need for alternative approaches that do not need direct observation of the sensing target.

In this work, we investigate a complementary paradigm human-as-a-sensor, where an individual's internal state is inferred by only the signals of others in the group. The key intuition is that internal states are not only expressed individually but are also reflected through social interaction dynamics \cite{pentland2010honest}. Recent work has shown that turn-taking, gaze functions, and multimodal nonverbal cues carry rich information about interaction structure and interpersonal states \cite{li2024socialinvolvement, turk2024understanding, tashiro23_gazefunctions}, suggesting that collaborators can serve as indirect sensors of one other's internal conditions \cite{lee23_turntaking, tashiro23_gazefunctions, gilani23_highstress}. For example, disengagement may manifest indirectly through reduced turn exchange, fewer directed responses, weaker gaze coordination, or changes in conversational flow \cite{skantze2021turntaking}. Building on this intuition, we hypothesize that an individual's internal state can be inferred from teammates alone during close collaboration, even when the target individual is never directly observed.  

This problem poses unique technical challenges. Unlike self-centric sensing, where signals are directly tied to the target individual, cross-person inference relies on indirect and distributed cues embedded in social interactions. Such evidence is often subtle, temporally misaligned, and entangled with group-level factors such as task difficulty or coordination patterns. Moreover, the signal is distributed across multiple participants and modalities, requiring models to capture complex dependencies across people and time rather than simply aggregating independent cues \cite{mueller23_multimediate}. As a result, naively applying standard multimodal models to others' signals may fail to extract the necessary underlying structure.

To address these challenges, we propose a Latent Group State Model (LGSM) that explicitly models shared interaction dynamics as an intermediate representation for cross-person inference. Rather than directly mapping teammates' signals to the target individual's state, LGSM first learns a latent group state representation that captures the evolving dynamics of the interaction. This latent state encodes how teammates respond, coordinate, and adapt to one another, providing a structured representation of the social dynamics. The model then performs
target conditioned inference, using this shared latent representation to estimate the internal states of the target individual. By decoupling interaction modeling from individual prediction, LGSM is more capable of extracting informative signals from indirect observations.

We evaluate our approach on a multimodal dataset of three-person teams performing a collaborative physical reasoning task. The dataset includes audio, transcriptions, facial behavior, and body pose for each participant, along with annotations of individual engagement and emergent leadership. We focus on the challenging setting where the target individual's signals are entirely excluded, and only teammates' signals are used for prediction. Under this constraint, experiment results show that LGSM consistently outperforms classical machine learning methods (Support Vector Machine, Random Forest) and deep learning baselines (Long Short Term Memory, Transformer), in metrics including accuracy, F1 score, and AUROC. Further analysis reveals that individual states are partially observable through social interaction patterns, particularly during interaction rich segments. 

In summary, this work makes the following contributions:

1. A novel human-as-a-sensor paradigm to infer internal states using only teammates' signals.

2. A Latent Group State Model that captures shared interaction dynamics under others-only inference.

3. Machine learning experiment results to show feasibility of the new paradigm on engagement and leadership. 

4. Analysis of when inference works and which modalities and interactions matter.

\section{Method}
\subsection{Problem Formulation}
We consider a collaborative setting in which a small group of participants jointly performs a task. Let $\mathcal{P} = \{1,2,3\}$ denote a triadic team, and let $i \in \mathcal{P}$ be a target individual whose internal state we aim to estimate. The remaining participants $\mathcal{P} \setminus \{i\} = \{j,k\}$ are referred to as teammates.

Each participant produces multimodal signals over time, including audio, language, facial behavior, and body pose. Let
\begin{equation}
X_p^{(m)}[t-W, t]
\end{equation}
denote the signal of participant $p \in \mathcal{P}$ for modality $m \in \mathcal{M}$ within a temporal window of length $W$ ending at time $t$.

Under the \textit{human-as-a-sensor} constraint, the goal is to estimate the internal state of the target individual using only the signals of their teammates:
\begin{equation}
X_{-i}[t-W, t] = \{ X_j^{(m)}, X_k^{(m)} \;|\; m \in \mathcal{M} \}
\end{equation}
\begin{equation}
y_i(t) = f\big(X_{-i}[t-W, t]\big)
\end{equation}

In this work, we focus on individual state estimation, formulated as two binary classification tasks for both engagement and leadership. This formulation explicitly excludes all-signals from the target individual, requiring the model to infer internal states solely from interaction dynamics. To address this challenge, we propose a LGSM that introduces an intermediate representation capturing shared interaction dynamics.

The model consists of three components:
\begin{enumerate}
    \item \textbf{Multimodal Encoding:} Teammates’ signals are encoded into modality-specific representations.
    \item \textbf{Latent Group State Modeling:} A shared latent representation $g_t$ is learned to capture interaction dynamics.
    \item \textbf{Target-Conditioned Inference:} The target individual’s state is predicted from the latent group state.
\end{enumerate}

Formally,
\begin{equation}
g_t = f_{\text{group}}\big(X_{-i}[t-W, t]\big), \quad
y_i(t) = f_{\text{target}}(g_t, q_i),
\end{equation}
where $q_i$ is a learned embedding representing the target slot (participant index in a canonical triad ordering), not the identity of a specific person.

This design decouples interaction modeling from individual inference, enabling the model to extract meaningful signals from indirect observations.

\subsection{Dataset Overview}
\begin{figure}
  \centering
  \includegraphics[width=0.8\linewidth]{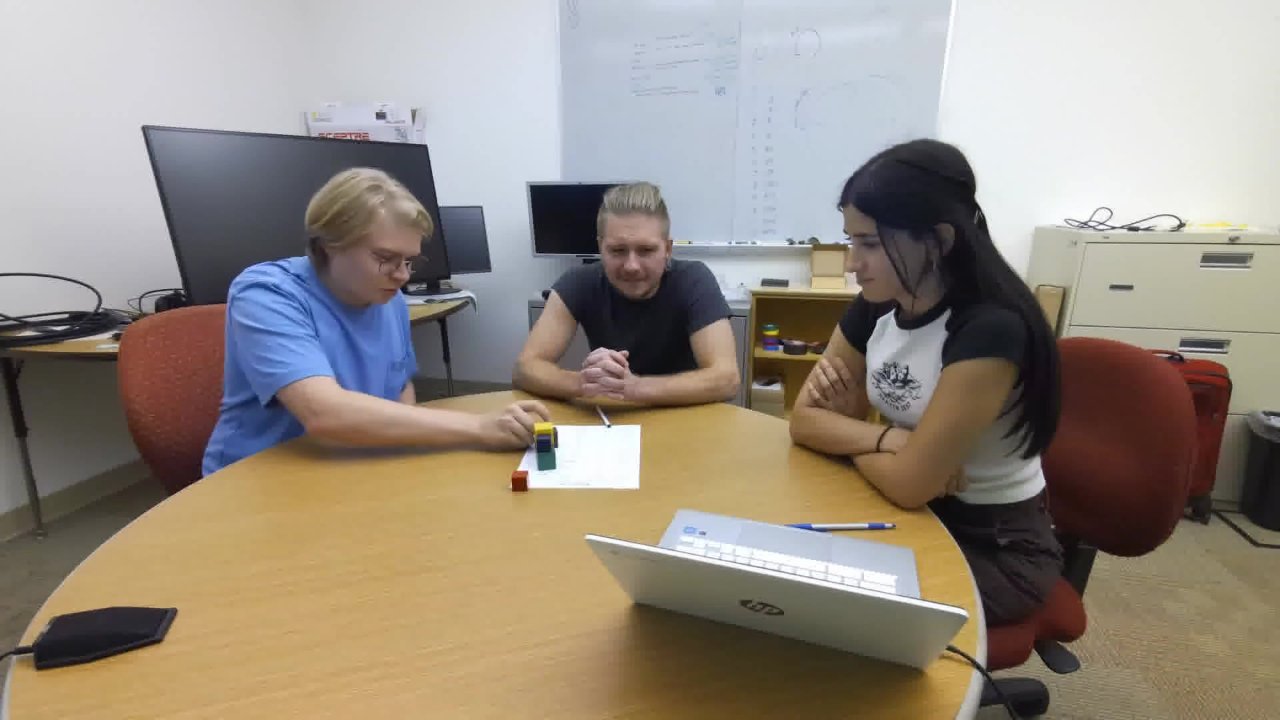}
  \caption{Example Task Scene}
  \Description{A figure showing an example interaction scene}
  \label{fig:task}
\end{figure}

We evaluate our approach on a multimodal dataset of triadic collaboration derived from a physical reasoning task. There are a total of 10 triads that teamed up and jointly solved a block weight estimation problem. An example scene is shown in Fig. \ref{fig:task}. The task equipment includes 6 blocks or varying weight, size, and color, a balance scale, a worksheet, and a computer. The participants can submit their answer of the block weight twice. There are three phases for the task: i) they are inferred the weight of the first block (10g), and estimate the weight of the other 5 blocks; ii) they receive a new block and estimate its weight without the help of the scale; iii) They need to predict the weight of the next hypothetical block and explain their reasoning (there is a Fibonacci array pattern in the block weights). The total data length is 170 minutes, with each triad varied from 9 to 34 minutes.

The original dataset does not include individual engagement and leadership labels and we designed an online study to annotate them. We segmented the video recordings into 15-second clips. There are a total of 3414 clips. For each participant, they would observe 10 clips from a random selection order, one clip from each group to avoid annotation bias. After each video, they were asked the questions "How engaged is each person" and "Is this person the leader of the team" for the left, middle, and right person. They could select "passive", "moderate", or "active" for each participant's engagement, and "follower", "mutual", or "leader" for each participant's leadership. Each clip was annotated by at least 3 annotators and we took the majority vote if their annotations differ. We recruited a total of 1128 annotators, which is 11280 valid annotations. The inter-rater agreements are 91.44\% and 89.57\% for engagement and leadership labels. We simplify the three-class original labels into a binary classification problem, by merging the "passive" and "moderate" classes for engagement, and "follower" and "mutual" classes for leadership. Although annotations were originally collected on three levels, class imbalance (minor class for engagement took only 11\%) motivated binarization for the present study. We therefore evaluate binary classification for engagement and leadership. 

We find the dataset to be particularly suitable for our setting because the task induces tightly coupled interaction, where participants continuously react to each other’s behavior. As a result, an individual’s internal state is partially reflected in the observable responses of their teammates, making it possible to study the human-as-a-sensor paradigm.

\subsection{Multimodal Signal Processing}

\emph{Video} We utilize three temporally synchronized camera streams, one per participant, to construct consistent person-centric video sequences. Each individual is tracked across frames and cropped into stable views, followed by normalization in spatial resolution and frame rate. In parallel, kinetics based skeletal data from three sensors are temporally aligned and assigned to participants using known identities, with joint positions expressed in a participant centered coordinate frame. When a primary camera view is unavailable, a secondary view is substituted and aligned via rigid Kabsch transformation using upper body keypoints, after which coordinates are re-centered. Given the seated interaction setup, only upper body joints are retained. Brief missing segments are interpolated and trajectories are smoothed to reduce noise. Facial features, including OpenFace landmarks, head orientation, and gaze, are associated with each participant, normalized for scale and translation, and provided in both raw and stabilized forms. 

\begin{figure}
  \centering
  \includegraphics[width=\linewidth]{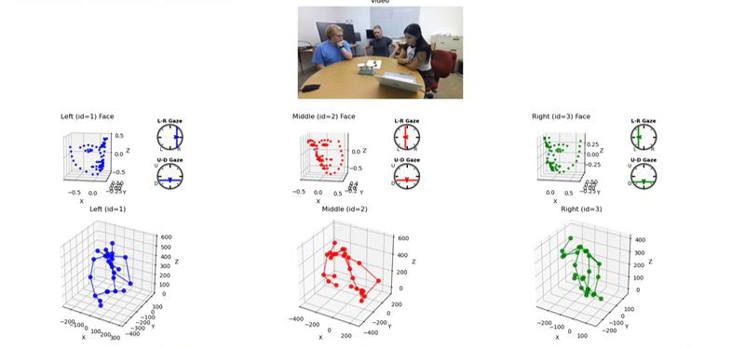}
  \caption{Video Processing Example Frame}
  \Description{A figure showing video feature extraction}
  \label{fig:video}
\end{figure}

\emph{Audio} This modality captures both verbal content and interaction dynamics. Speech transcripts are generated using Google Cloud ASR and Whisper, then manually corrected and segmented at the participant level with precise temporal boundaries. From these annotations, we derive group level turn-taking features, including turn order, duration, inter-turn pauses, speaker transitions, and overlapping speech. Overlaps are further differentiated into functional categories. These categories include successful interruptions (floor taking), unsuccessful attempts (butting in), and brief acknowledgment signals (backchanneling). Backchannel instances are identified through an LLM-based procedure that evaluates the interrupting segment relative to the ongoing utterance context. All dialogue features are temporally aligned with other modalities. 

\begin{figure}
  \centering
  \includegraphics[width=0.8\linewidth]{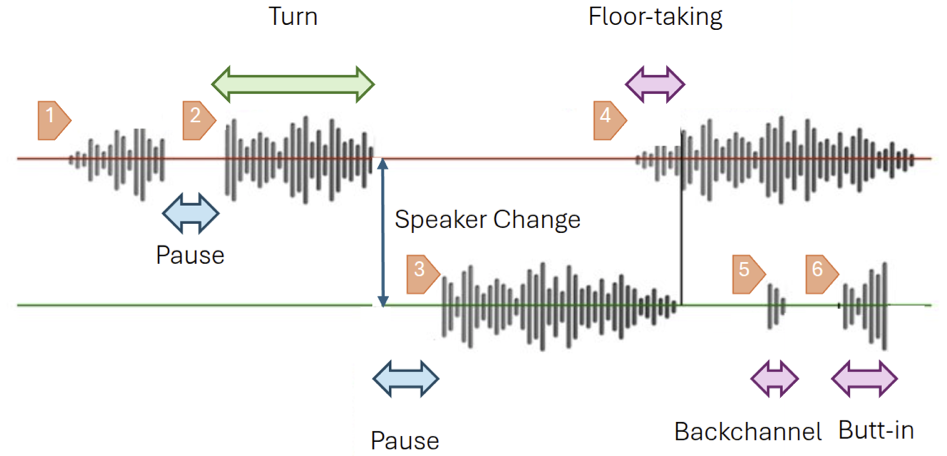}
  \caption{Conversation Turn-taking Events}
  \Description{Conversation Turn-taking Events}
  \label{fig:turn}
\end{figure}

\emph{Acoustic} The acoustic modality comprises both prosodic speech descriptors and affective cues. Low-level features are extracted using Parselmouth \cite{jadoul2018introducing}, including pitch, harmonic-to-noise ratio (HNR), mel-frequency cepstral coefficients (MFCCs), energy, jitter, shimmer, and silence ratio. These features reflect vocal stress through elevated jitter and reduced HNR, engagement and dominance through energy, and coordination breakdowns through prolonged silence \cite{voleti2019review}\cite{meza2023teamwork}. In addition, utterance level sentiment probabilities (neutral, happy, sad, angry) are obtained using SUPERB \cite{yang2021superb}. Both feature sets are computed over non-overlapping 10-second windows and synchronized with the corresponding video segments. 

\emph{Speaker-attributed Padding} In order to have signals without target participant's signals, we applied a speaker-attributed silence padding to the audio files before signal processing. Given oracle speaker diarization, we extract participant-specific speech segments from the shared audio stream. To mitigate boundary artifacts introduced by hard segment cuts, each segment is temporally extended with 100 ms of context before and after its boundaries. Padding is constrained to avoid overlap with adjacent non-target speech. Acoustic features are computed on the padded signals. 

\begin{figure}
  \centering
  \includegraphics[width=0.8\linewidth]{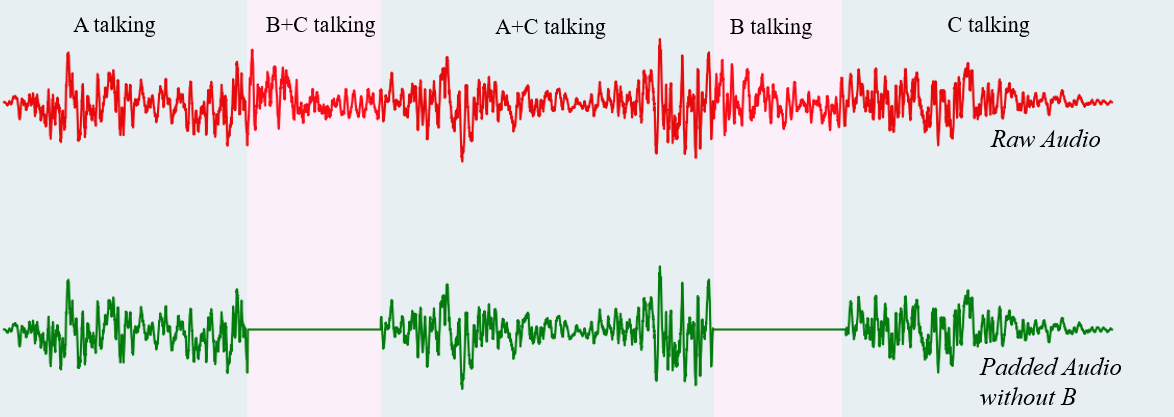}
  \caption{Extract Target-free Audio}
  \Description{Padding the target audio off}
  \label{fig:audioPadding}
\end{figure}

\emph{Target Leakage Audit}
To ensure that the others-only setting strictly excludes information from the target participant, we conduct a systematic audit of potential target signal leakage across all modalities and feature construction steps. First, all raw inputs associated with the target individual are removed prior to feature extraction, including video frames, facial features, body pose, and speech segments. All remaining features are computed exclusively from the two teammates. For interaction derived features, such as turn-taking and floor-taking, we recompute these statistics using only teammate interactions after removing the target's contributions, rather than masking features computed from the full group. In the audio pipeline, speaker attributed segmentation is applied before feature extraction, and padding is constrained to include only silence or same speaker context, preventing contamination from target speech. Finally, we verify that no feature explicitly or implicitly encodes target presence, such as through missingness patterns or residual timing cues.

\subsection{Latent Group State Model}
We model cross-person inference through a latent variable formulation, where a shared group interaction state mediates the relationship between teammates and an individual’s internal state.

\paragraph{Modeling Assumption.}
We assume that collaborative interaction gives rise to a latent group state $g_t$ that captures shared dynamics such as coordination, agreement, and collective reasoning. Teammates’ observable signals provide evidence for this latent state, while the target individual’s internal state is conditionally dependent on it:
\begin{equation}
X_{-i} \rightarrow g_t \rightarrow y_i.
\end{equation}

This formulation reflects the hypothesis that internal states are not directly observable, but are partially externalized through social interaction dynamics. Directly mapping teammates’ signals to the target state can lead to overfitting or reliance on spurious correlations. To address this, we introduce an intermediate latent representation that captures shared interaction structure. This design separates interaction modeling and individual inference. Interaction modeling extracts group level dynamics from teammates and individual inference maps shared dynamics to a specific individual.

\paragraph{Latent Group-State Inference.}
Given teammates’ multimodal inputs $X_{-i}$, we model the posterior over the latent group state using a variational encoder:
\begin{equation}
q_\phi(g_t \mid X_{-i}) = \mathcal{N}(\mu, \mathrm{diag}(\sigma^2)),
\end{equation}
where $\mu$ and $\sigma$ are predicted by a neural network encoder.

Teammate representations are concatenated and encoded as:
\begin{equation}
h = f_{\text{enc}}(X_{-i}), \quad
\mu = W_\mu h, \quad
\log \sigma^2 = W_\sigma h.
\end{equation}

We adopt a shared latent representation to capture interaction dynamics that are not attributable to any single participant. The latent bottleneck encourages:
\begin{itemize}
    \item compression of distributed social signals,
    \item abstraction of coordination patterns,
    \item robustness to individual variability.
\end{itemize}

\paragraph{Stochastic Representation.}
We sample the latent group state using the reparameterization trick:
\begin{equation}
g_t = \mu + \sigma \odot \epsilon, \quad \epsilon \sim \mathcal{N}(0, I).
\end{equation}

Because teammates provide incomplete evidence about the target individual, we model uncertainty explicitly. This improves robustness and prevents overconfident predictions in ambiguous interaction contexts.

\paragraph{Target-Conditioned Inference.}
To infer the state of a specific individual, we condition the decoder on a learned embedding $q_i$ that indicates which participant slot is being predicted. In practice, $q_i$ does not encode person identity and is shared across folds. It only specifies whether the hidden target corresponds to slot 1, 2, or 3 in the canonical group ordering. This allows target-conditioned inference under a leave-one-group-out (LOGO) evaluation without requiring any information about unseen test participants. Then, the prediction is computed as:
\begin{equation}
\hat{y}_i = f_{\text{target}}(g_t, q_i).
\end{equation}

The same interaction context may carry different implications for different individuals. For example, a highly interactive discussion may indicate engagement for one participant but disengagement for another. Target conditioning enables the model to:
\begin{itemize}
    \item extract individual-specific signals from shared context,
    \item avoid collapsing predictions into group-level averages,
    \item support consistent inference across multiple targets.
\end{itemize}

The model is trained using a variational objective:
\begin{equation}
\mathcal{L} = \mathbb{E}_{q_\phi(g_t \mid X_{-i})}[\log p(y_i \mid g_t, q_i)] 
- \beta \, \mathrm{KL}\big(q_\phi(g_t \mid X_{-i}) \,\|\, \mathcal{N}(0, I)\big).
\end{equation}

The KL term encourages a structured latent space, preventing overfitting to specific interaction patterns and improving generalization across teams. The mean positive label distribution is 68.7\% and 67.6\% for engagement, and 37.2\% and 37.9\% positive labels for leadership on the training and test sets.

\paragraph{Summary.}
LGSM models cross-person inference as a two-stage process: inferring a shared latent representation of interaction dynamics from teammates, and conditioning on this representation to estimate an individual’s internal state. This design aligns with the human-as-a-sensor paradigm and enables robust inference under the others-only constraint.

\begin{table*}
\centering
\caption{Performance comparison across baselines and the proposed LGSM model under different conditions.}
\label{tab:results}
\setlength{\tabcolsep}{4pt}
\begin{tabular}{llccccc}
\toprule
\textbf{Family} & \textbf{Model} & \textbf{Condition} & \textbf{Target} & \textbf{Accuracy} & \textbf{AUROC} & \textbf{Macro-F1} \\
\midrule
Tabular Baseline & RF  & all-signals   & Engagement & 0.679 & \textbf{0.715} & 0.633 \\
Tabular Baseline & SVM & all-signals   & Engagement & 0.653 & 0.679 & 0.602 \\
Tabular Baseline & RF  & all-signals   & Leadership & \textbf{0.736} & \textbf{0.703} & 0.589 \\
Tabular Baseline & SVM & all-signals   & Leadership & 0.692 & 0.675 & 0.596 \\
Tabular Baseline & RF  & others-only   & Engagement & 0.575 & 0.553 & 0.492 \\
Tabular Baseline & SVM & others-only   & Engagement & 0.553 & 0.547 & 0.507 \\
Tabular Baseline & RF  & others-only   & Leadership & 0.682 & 0.548 & 0.475 \\
Tabular Baseline & SVM & others-only   & Leadership & 0.580 & 0.534 & 0.493 \\
\midrule
Sequential Baseline & LSTM & all-signals & Engagement & 0.645 & 0.663 & 0.610 \\
Sequential Baseline & Transformer & all-signals & Engagement & 0.565 & 0.586 & 0.518 \\
Sequential Baseline & LSTM & all-signals  & Leadership & 0.701 & 0.613 & 0.556 \\
Sequential Baseline & Transformer & all-signals  & Leadership & 0.554 & 0.550 & 0.483 \\
Sequential Baseline & LSTM & others-only   & Engagement & 0.503 & 0.562 & 0.355 \\
Sequential Baseline & Transformer & others-only & Engagement & 0.447 & 0.536 & 0.333 \\
Sequential Baseline & LSTM & others-only & Leadership & 0.422 & 0.549 & 0.334 \\
Sequential Baseline & Transformer & others-only & Leadership & 0.373 & 0.554 & 0.325 \\
\midrule
VLM Baseline & GPT 4.1 & all-signals & Engagement & \textbf{0.825} & 0.595 & \textbf{0.900}\\
VLM Baseline & GPT 4.1 & all-signals & Leadership & 0.430 & 0.456 & 0.562\\
VLM Baseline & GPT 4.1 & others-only & Engagement & 0.622 & 0.519 & \textbf{0.742}\\
VLM Baseline & GPT 4.1 & others-only & Leadership & 0.357 & 0.439 & 0.237\\
\midrule
Novel & LGSM & all-signals   & Engagement & 0.659 & 0.665 & 0.642 \\
Novel & LGSM & all-signals   & Leadership & 0.715 & 0.683 & \textbf{0.687} \\
Novel & LGSM & others-only   & Engagement & \textbf{0.635} & \textbf{0.603} & 0.598 \\
Novel & LGSM & others-only   & Leadership & \textbf{0.692} & \textbf{0.639} & \textbf{0.643} \\
\bottomrule
\end{tabular}
\end{table*}

\section{Machine Learning Experiments}

\subsection{Baseline Hierarchy}

We evaluate human-as-a-sensor prediction from multimodal nonverbal and interaction signals. Labels are derived from individual engagement and emergent leadership. All results are reported under LOGO cross validation across 10 groups, which provides a strict generalization setting across teams. To make model comparisons interpretable, we use a hierarchical baseline design:

\begin{enumerate}
    \item \textbf{Traditional tabular baselines.} We train Random Forest (RF) and Support Vector Machine (SVM) classifiers on pooled hand-engineered multimodal features (263 dimensions in total). These models provide low-variance reference baselines under explicit feature summarization.

    \item \textbf{Sequence baselines.} We train Long Short-Term Memory (LSTM) and Transformer models on higher-dimensional sequential and contextual representations (2573 dimensions in total), which preserve richer temporal dynamics and cross-participant structure than tabular baselines.

    \item \textbf{Vision-language model baseline.} We include GPT-4.1 as a strong generic visual reasoning baseline rather than a fully temporally matched multimodal baseline. GPT-4.1 receives 30 sampled frames of the interaction scene and detects the target's engagement/leadership. In the others-only setting, the target participant is not visible to the model. We detect the target region and mask with a universal color in every frame and provide only the visible teammates.

    \item \textbf{Theory-motivated proposed model.} Our proposed LGSM models a shared latent group state and predicts target outcomes from latent evidence.
\end{enumerate}

Across all 4 levels of models, we compare them two input conditions. Our central question is not whether direct sensing remains best, but whether socially reflected evidence from teammates is sufficiently informative to support useful inference when direct sensing is unavailable. 
\begin{itemize}
    \item All-signals: include the target participant plus peers
    \item Others-only: exclude the target participant to test social inference from peers alone
\end{itemize}

Our evaluation metrics are accuracy, AUROC, and Macro-F1. A compact hierarchy summary is shown in Table \ref{tab:results}.

\subsection{Results}

As shown in Table~\ref{tab:results}, access to the target participant's own signals generally provides an easier prediction setting, but the strongest model depends on the task and metric. We do not observe a single model dominating across all metrics, highlighting trade-offs between overall accuracy, ranking quality, and class balance. In the all-signals condition, engagement is best captured by the VLM baseline in terms of accuracy and Macro-F1 (GPT-4.1: 0.825 accuracy, 0.900 Macro-F1), while RF achieves the highest AUROC (0.715). For leadership, RF obtains the best accuracy and AUROC (0.736 and 0.703), whereas LGSM yields the best Macro-F1 (0.687). These results indicate that when direct self-centric cues are available, strong conventional baselines remain competitive. VLM performs very well on engagement because it is largely expressed through salient visual and behavioral cues, but they struggle with leadership because leadership is a relational, temporally extended, and interaction-dependent construct that cannot be reliably inferred from isolated visual snapshots without modeling group dynamics. This highlights the importance of structured social signal processing pipelines, as they explicitly model temporal interaction patterns and cross-participant dependencies, that generic VLMs lack when applied to isolated visual inputs.

The central result appears in the more challenging others-only condition, which directly tests the human-as-a-sensor hypothesis. For engagement, LGSM achieves the best accuracy (0.635) and AUROC (0.603), outperforming RF, SVM, LSTM, and Transformer, and also exceeding GPT-4.1 on both metrics. GPT-4.1 attains the highest Macro-F1 for engagement (0.742), suggesting better class balance, but its lower accuracy and AUROC indicate weaker overall decision quality under indirect sensing alone. For leadership, LGSM is the strongest others-only model on all three metrics, reaching 0.692 accuracy, 0.639 AUROC, and 0.643 Macro-F1. To quantify the reliability and practical significance of model comparisons, we computed 95\% bootstrap confidence intervals (CIs) between the best performing model LGSM and the RF, SVM, and GPT-4.1 under the others-only condition, for both engagement and leadership. We report the CIs for the accuracy, consistent with prior cross-validation evaluation . We also conduct a paired Wilcoxon signed-rank test between each pair. These results are presented in Table \ref{tab:others_only_avg_pairwise}

\begin{table}[t]
\centering
\caption{Others-only pairwise differences between LGSM and baselines, with 95\% bootstrap CIs and Wilcoxon p-values}
\label{tab:others_only_avg_pairwise}
\begin{tabular}{llcc}
\toprule
Task & Comparison & $\Delta$ Mean [95\% CI] & p-value\\
\midrule
\multirow{2}{*}{Engage}
& LGSM $-$ RF  & +0.132 [ +0.109, +0.155 ] & <0.001\\
& LGSM $-$ SVM & +0.188 [ +0.165, +0.211 ] & <0.001\\
& LGSM $-$ GPT-4.1 & +0.013 [-0.010, +0.036] & 0.266\\
\midrule
\multirow{2}{*}{Leader}
& LGSM $-$ RF  & +0.010 [ -0.012, +0.032 ] & 0.373\\
& LGSM $-$ SVM & +0.112 [ +0.089, +0.135 ] & <0.001\\
& LGSM $-$ GPT-4.1 & +0.335 [ +0.313, +0.357] & <0.001\\
\bottomrule
\end{tabular}
\end{table}

\begin{figure}
  \includegraphics[width=\linewidth]{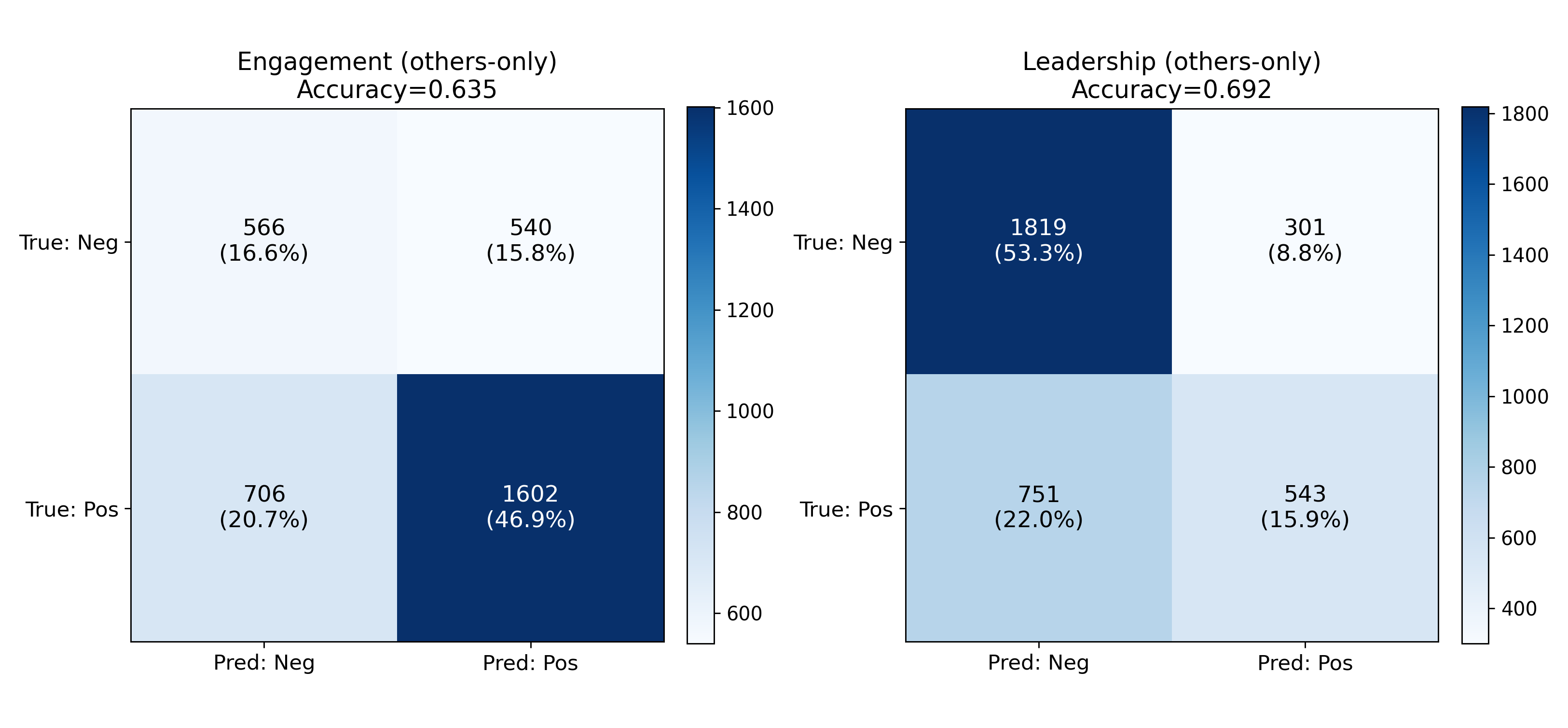}
  \caption{LGSM Confusion Matrix for Each Task}
  \label{fig:confusion_matrix}
\end{figure}

A notable property of LGSM is its robustness when the target participant is removed. From all-signals to others-only, LGSM's accuracy drops by only 0.024 for engagement and 0.023 for leadership, which is substantially smaller than the corresponding drops for RF (0.104 and 0.054) and especially for the sequential baselines (LSTM drops by 0.142 for engagement and 0.279 for leadership). The LGSM model showed asymmetric class behavior across both tasks. Table \ref{tab:lgsm_per_class} shows the per-class precision, recall, and F1 scores for the others-only LGSM model, and the confusion matrices are shown in Figure \ref{fig:confusion_matrix}. The confusion matrices indicate that LGSM is more reliable on the negative class in leadership and the positive class in engagement, which are the majority classes. Overall, the matrices support the pattern that performance gains come mainly from stronger class separation, while minority-class remains the main bottleneck.

\begin{table}[t]
\centering
\caption{Per-class performance and confusion matrices for LGSM under the others-only setting (N=3414)}
\label{tab:lgsm_per_class}
\begin{tabular}{llccc}
\toprule
Task & Class & Precision & Recall & F1 \\
\midrule
\multirow{3}{*}{Engagement} 
& Negative (0) & 0.481 & 0.682 & 0.564 \\
& Positive (1) & 0.809 & 0.648 & 0.719 \\
\midrule
\multirow{3}{*}{Leadership}
& Negative (0) & 0.748 & 0.815 & 0.780 \\
& Positive (1) & 0.645 & 0.551 & 0.594 \\
\bottomrule
\end{tabular}
\end{table}

Finally, the baseline hierarchy itself is informative. Despite having access to richer temporal inputs, LSTM and Transformer do not outperform the classical tabular baselines, especially in the LOGO cross validation setting. This likely reflects the small number of groups and the difficulty of learning stable temporal dependencies from high-dimensional multimodal streams. In this regime, modeling the correct social structure appears more important than increasing model capacity alone. 

\section{Analysis}

We next analyze when and why the human-as-a-sensor paradigm works. We focus detailed analysis on engagement because it offers clearer behavioral interpretation and denser indirect evidence \cite{feng2024heterogenous}. We focus on the LGSM model under the others-only setting because it most directly tests whether a target individual's state can be inferred from teammates alone. The analyses below examine which group interaction patterns are associated with better performance and which modalities provide the strongest indirect evidence. 

\subsection{Feasibility of Human-as-a-sensor}
\begin{figure}
  \includegraphics[width=\linewidth]{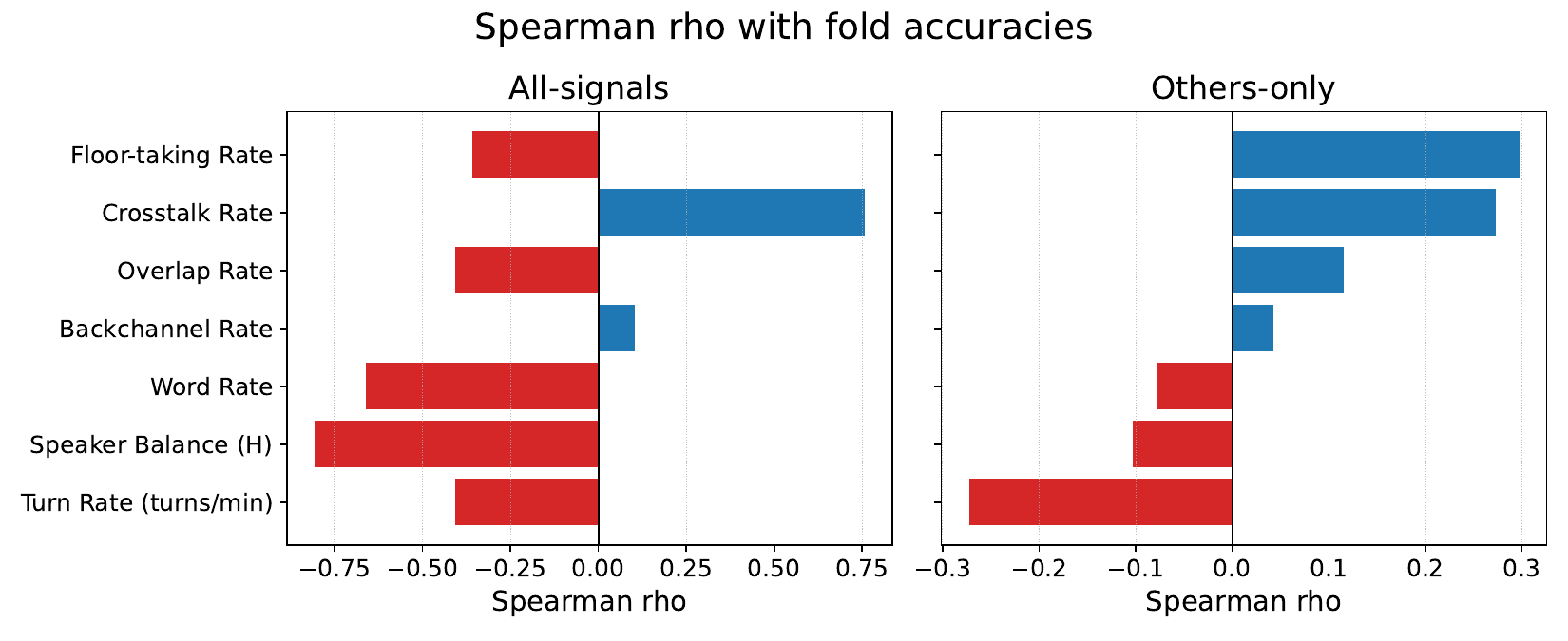}
  \caption{Feature Correlation with Performance}
  \label{fig:feature_correlation}
\end{figure}

Figure \ref{fig:feature_correlation} shows that others-only performance is highest when the group interaction is behaviorally active and socially responsive. In the others-only condition, the strongest positive associations with fold accuracy are observed for floor-taking rate and crosstalk rate, with overlap rate and backchannel rate showing smaller positive trends. In contrast, word rate, speaker balance, and turn rate are negatively associated with performance. This pattern suggests that indirect engagement inference is easiest not when groups are simply more talkative, but when teammates are actively negotiating the conversational floor and reacting to one another in real time. 

The all-signals condition shows a different correlation profile. Once the target participant's own behavior is available, performance is less dependent on the same indirect social traces that drive others-only inference. In particular, crosstalk remains positively related to performance, but several aggregate interaction measures show weak or negative associations. This contrast is consistent with the core premise of the paper: when direct sensing is removed, the model must rely more heavily on socially reflected evidence embedded in teammates' behavior.

\begin{figure}
  \includegraphics[width=0.8\linewidth]{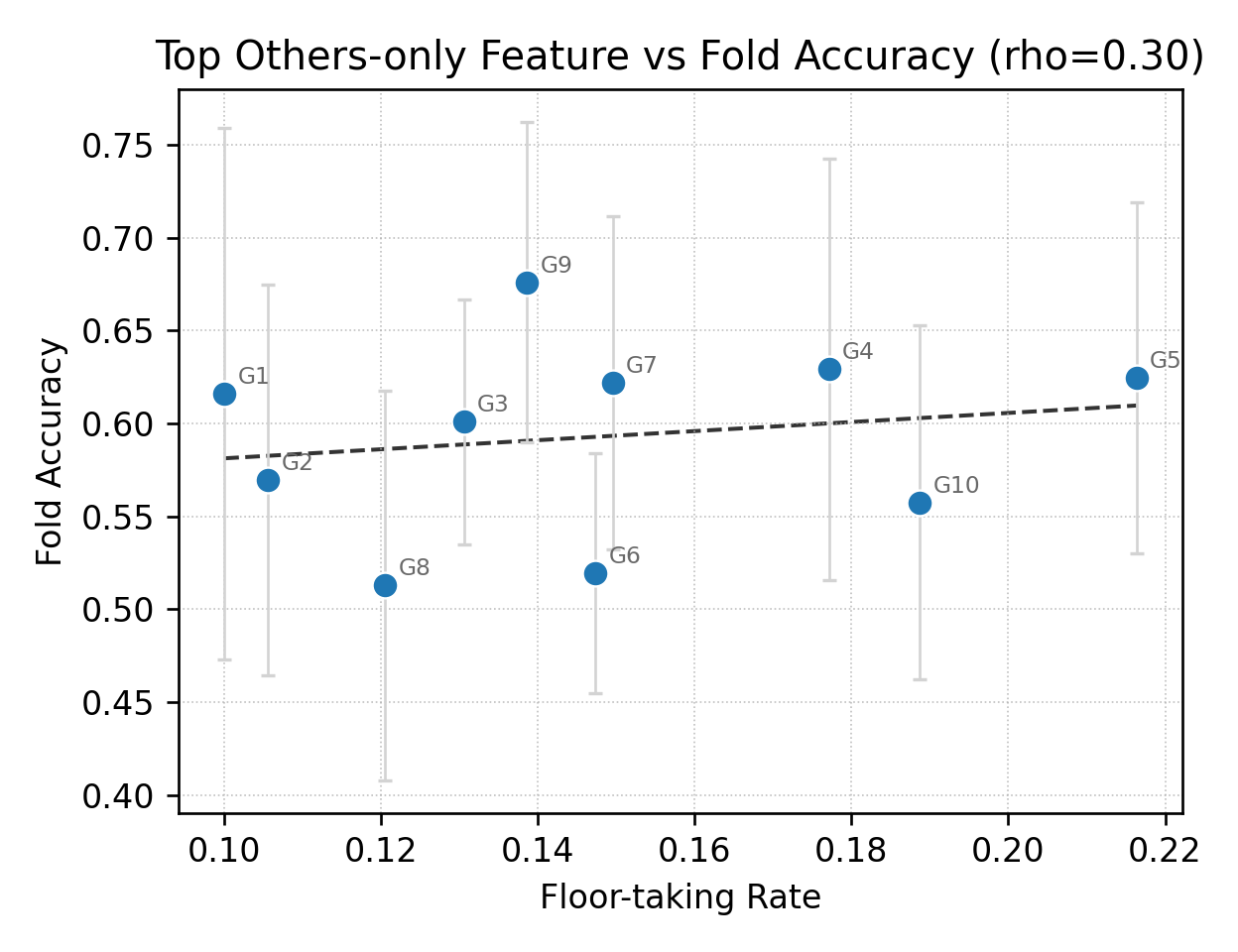}
  \caption{Floor-taking Rate vs. Model Performance}
  \label{fig:turntaking_scatter}
\end{figure}

\begin{figure}
  \includegraphics[width=0.8\linewidth]{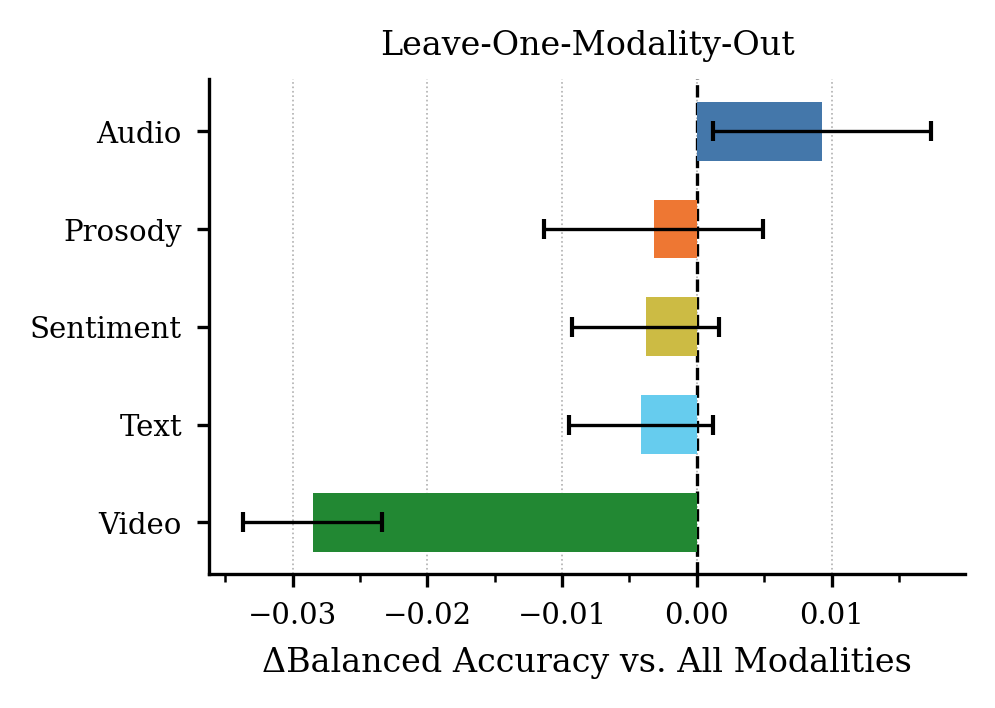}
  \caption{Modality Ablation Results}
  \label{fig:modality_ablation}
\end{figure}

\subsection{Group Level Performance}

Figure \ref{fig:turntaking_scatter} zooms in on the strongest single interaction cue in the others-only setting: floor-taking rate. Across LOGO folds, higher floor-taking rates are associated with higher model accuracy, with a modest positive correlation of $\rho = 0.30$. This indicates that groups in which participants more actively take and contest the conversational floor tend to make the target participant's engagement easier to infer from teammates alone. 

The relationship is not deterministic. Groups with similar floor-taking rates can still produce noticeably different accuracies, which suggests that floor-taking is only one observable proxy for a broader interaction regime. In practice, the model appears to benefit from combinations of cues, including crosstalk, and overlap.

\subsection{Modality Ablation Study}
Figure~\ref{fig:modality_ablation} reports a leave-one-modality-out analysis relative to the full multimodal model. The clearest result is that video is the most important modality. Removing video causes the largest decrease in balanced accuracy, by roughly three percentage points relative to the full model, far exceeding the effect of removing any other modality. This indicates that visual behavior carries the strongest indirect evidence for engagement in the others-only setting. Teammates' facial responses, head movements, body orientation, and posture likely reflect attention, responsiveness, and coordination throughout the task, making video particularly informative for recovering the latent group interaction state.

In contrast, removing text, sentiment, or prosody results in small performance changes around zero. These modalities appear to provide complementary but partly redundant information once visual behavior is available. Their smaller contribution is still meaningful: language and vocal expression can refine engagement inference, but they do not dominate the signal in the same way as video.

Interestingly, removing the audio modality slightly improves performance on average. Although this effect is modest compared with the video ablation, it suggests that not every modality transfers equally well across groups. One plausible interpretation is that some audio-derived cues are more sensitive to the padding we applied to the cross talks. More broadly, this result reinforces that multimodality is not simply adding more channels. It is about combining channels whose information is stable and socially informative.

\section{Discussion}

The results support the central premise of this paper: an individual's internal state is partially externalized through the behavior of others during collaboration. Even when the target participant is entirely excluded, the models retain non-trivial predictive power, and LGSM reaches 0.635 accuracy for engagement and 0.692 accuracy for leadership. This suggests that teammates act as indirect sensors of the target's state through interaction evidence such as responsiveness, conversational flow, coordination patterns, and shared task dynamics. In other words, internal states in teams are not only individually expressed, and they are also socially reflected.

The results also hints on what type of modeling fits this problem. Cross-person inference is not simply a standard missing-modality problem in which one removes a subset of input channels and expects a generic model to remain effective. Instead, the relevant evidence is indirect, distributed across multiple people, and entangled with group-level dynamics. LGSM is specifically designed for this setting: it first compresses teammates' multimodal behavior into a latent group state and then performs target-conditioned inference from that shared representation. Its advantage in the others-only condition suggests that this intermediate latent structure is useful for isolating socially meaningful signals that are difficult to recover through direct feature pooling or generic sequence modeling.

At the same time, the all-signals condition remains easier and often stronger overall, particularly for AUROC and for the strongest tabular baselines. This indicates that teammates provide informative but incomplete evidence about a person's internal state. Therefore, the human-as-a-sensor paradigm should be viewed as a complementary sensing strategy rather than a replacement for direct observation. Its value is greatest in settings where direct sensing is unavailable, degraded, or intentionally restricted due to privacy constraints, sensor failure, occlusion, or limited camera coverage. Under precisely these conditions, LGSM shows the clearest benefit.

Another important implication is methodological. The strong performance of RF and SVM, and the comparatively weak performance of LSTM and Transformer, suggests that more expressive models do not automatically translate into better generalization in this dataset. Given the limited number of groups and the strict LOGO evaluation, high-capacity sequence models may be more vulnerable to overfitting group-specific patterns. The relative success of LGSM therefore likely comes not from greater capacity alone, but from a better inductive bias, that it encodes the assumption that social interaction is mediated by a shared latent state.

The discrepancy between metrics in the others-only engagement setting is also informative. GPT-4.1 achieves the highest Macro-F1, whereas LGSM achieves the highest accuracy and AUROC. This suggests that different models trade off overall correctness, ranking quality, and per-class balance in different ways. For social-state prediction, where class distributions may be uneven, aggregate performance should therefore be interpreted carefully. Future analysis should report per-class behavior and calibration in addition to overall metrics.

More broadly, these findings open a new direction for privacy-aware and socially aware multimodal systems. A system that can infer disengagement from teammates' behavior could remain functional when the target person's own camera or microphone is unavailable. However, the remaining gap between all-signals and others-only performance highlights the limits of indirect inference. Such predictions should be treated as probabilistic social evidence rather than definitive measurements of a person's internal state. This reinforces the importance of uncertainty-aware outputs, transparent use, and informed consent in any real-world deployment.

Overall, Table~\ref{tab:results} shows that human-as-a-sensor inference is feasible, especially when the model explicitly captures shared interaction structure. The results contribute both an empirical finding and a modeling insight: individual internal states are partially observable through teammates, and latent group-state modeling provides an effective mechanism for making that information usable.

\section{Limitations}

This work is subject to several limitations that primarily relate to data scale, task scope, and observability. The empirical evaluation is based on a small and homogeneous sample within a constrained collaborative context, which limits the generalizability of the findings across broader interaction settings. In addition, the study focuses on a narrow set of internal states, leaving open questions about the extent to which the proposed framework applies to a wider range of socially relevant constructs. Furthermore, the formulation of others-only inference introduces an inherent partial observability constraint. While leveraging information from teammates provides meaningful signals, it does not fully substitute for direct access to the target individual, suggesting that such approaches are complementary rather than comprehensive. Future work should therefore aim to validate the framework under more diverse conditions, including larger and more heterogeneous populations, varied interaction contexts, and expanded representations of internal states.

\section{Conclusion}

We introduced the human-as-a-sensor paradigm for multimodal state sensing and investigated whether an individual's internal states can be inferred without directly observing that individual. To address this problem, we proposed a Latent Group State Model (LGSM) that infers a shared latent representation of group interaction dynamics from teammates' multimodal behavior and then performs target-conditioned prediction.

Experiments on triadic collaborative problem-solving show that this form of cross-person inference is feasible. Under the challenging others-only condition, LGSM is the strongest overall model, particularly in terms of accuracy and AUROC, demonstrating that teammates contain meaningful information about a target participant's engagement and leadership when shared interaction structure is modeled explicitly. Our analysis further shows that performance is highest in socially dense interactions characterized by stronger floor-taking and crosstalk, and that video provides the most important indirect signal in this dataset. 

Taken together, these findings suggest that individual internal states are not only expressed by the person but are also partially externalized through others' behavior. More broadly, this work opens a new direction for privacy-aware and robust multimodal interaction analysis, especially in settings where direct sensing is unavailable, degraded, or intentionally limited. 

As larger, more diverse datasets become available, the proposed framework could be further strengthened by integrating recent advances in group-state sensing, particularly in modality and group-state fusion. An important next step is to move beyond the current extreme setting in which all target modalities are absent, and instead study more realistic intermediate cases with partial modality loss, such as vision opt-out or partial sensor failure, as well as settings in which the number of people without accessible signals varies across the interaction. Improving robustness under such variable missing-modality and missing-participant conditions presents an important and practically relevant challenges for future work.

\section{Safe and Responsible Innovation Statement}

This work offers potential benefits for privacy preserving and robust multimodal interaction systems. However, inferring internal states from other's behavior raises important ethical considerations around consent, transparency, and unintended surveillance. We mitigate risks by using de-identified data, limiting sensitive attribute inference, and evaluating models for bias across participants. The system should be deployed only in contexts with informed consent and clear user benefit. 

\bibliographystyle{ACM-Reference-Format}
\bibliography{references}

\appendix

\end{document}